\documentclass[11pt]{article}
\usepackage[a4paper,margin=1in]{geometry}
\usepackage[T1]{fontenc}
\usepackage{lmodern}
\usepackage{amsmath,amssymb}
\usepackage{booktabs}
\usepackage{graphicx}
\usepackage{array}
\usepackage{multirow}
\usepackage{xcolor}
\usepackage{hyperref}
\usepackage{url}
\usepackage{microtype}

\hypersetup{
  colorlinks=true,
  linkcolor=blue!50!black,
  citecolor=blue!50!black,
  urlcolor=blue!50!black
}

\newcommand{\method}{SOLAR-MA}
\newcommand{\plan}{\mathcal{G}}
\newcommand{\nodes}{\mathcal{V}}
\newcommand{\edges}{\mathcal{E}}

\title{\method: Automated ReAct with Planning-Time Determinism\\and Bounded Repair}
\author{
Mo Zhang\\
The Hong Kong University of Science and Technology (Guangzhou)\\
\small DCAI, Guangzhou, China\\
\small \texttt{mzhang574@connect.hkust-gz.edu.cn}
}
\date{Preprint, December 2026}

\begin{document}
\maketitle

\begin{abstract}
Large language model (LLM) agents remain expensive and brittle on long-horizon
tasks that combine transient tool failures, missing capabilities, conflicting
inputs, and multi-step tool use. Standard ReAct asks the model to decide the
next action after every observation, while one-shot planners commit to a long
route before observing real tool outputs. We present \method, a plan-centric
multi-agent framework that treats the model as a \emph{necessary intervention}
rather than the sole general solver. \method{} combines (i) a deterministic
plan runtime with explicit tool, rule, and merge nodes; (ii) an \textbf{automated
ReAct} loop in which one fused LLM call performs semantic reasoning and emits a
bounded chunk of deterministic nodes, which is executed before the next
semantic boundary; (iii) an Engineer agent that performs branch-scoped repair
and verified tool growth for capability gaps; and (iv) immutable task/hard
constraints plus no-progress and token-budget guards. On a controlled 336-run
benchmark with composite faults and parallel tasks, the plan-graph mainline
solves 84/84 tasks versus 82/84 for a legacy state machine, 72/84 for ReAct,
and 0/84 for a vanilla LLM, while reducing average tokens by 74.0\% relative
to the legacy state machine. On GAIA Level-1, the fused automated-ReAct arm
solves 36/53 tasks; on a 43-task paired subset where the ReAct baseline
completed before an external search-API quota stop, automated ReAct solves
29/43 versus 24/43 for ReAct (+11.6 percentage points; 5 fused-only vs 0
ReAct-only discordant tasks; exact two-sided McNemar $p=0.0625$), while
reducing mean tokens from 682k to 24.6k and avoiding all 60-LLM-call cap
failures. We provide a reproducible implementation and report the partial
baseline, non-significant two-sided test, and confounds; this preprint will be
updated with a fuller 53-task ReAct baseline and component ablations.
\end{abstract}

\section{Introduction}

LLM-based agents have moved from single-step tool use to multi-agent systems
that plan, call external tools, inspect observations, and recover from errors.
The dominant interaction pattern remains ReAct~\cite{yao2023react}: after each
tool result, the model receives the updated trajectory and chooses the next
action. This pattern is flexible, but long-horizon execution exposes three
practical costs. First, the number of LLM calls grows with the number of
observations, even when many steps are deterministic (for example, reading a
file, extracting a field, transforming text, or merging results). Second,
transient tool failures, missing tools, and malformed arguments become extra
reasoning turns and often lead to repeated loops. Third, failure recovery is
global: a local failure may trigger repeated planning of the entire task, or
it may be handled without preserving original hard constraints.

The opposite extreme---a planner that produces the entire tool-level route
before execution---also has a failure mode. A full plan must predict future
observations that are not yet available: a page may be blocked, a field may be
null, a tool may not exist, or the evidence may require a different branch.
Once such an observation arrives, a static plan can become structurally
invalid, and repairing the whole plan is both expensive and difficult to
scope. Our experience with long-horizon tasks suggests that the right question
is not ``one big plan or one action per LLM call,'' but:

\begin{quote}
\emph{Where should the model intervene, and what deterministic work can the
runtime execute between interventions?}
\end{quote}

This view treats the model as a \emph{necessary intervention}: it is essential
for semantic interpretation, ambiguous decisions, and repair, but it is not the
only general solution. High-determinism steps should be executed by a runtime
with explicit dependencies, retries, constraints, and budgets. We call the
resulting execution pattern \textbf{automated ReAct}: one LLM call reasons over
the current observation and either returns a final answer or emits a bounded
chunk of deterministic tool/rule/merge nodes; the runtime executes that chunk
without further LLM calls; the chunk output becomes the observation for the
next semantic boundary.

We present \method, a plan-centric multi-agent framework that implements this
principle. Its execution substrate separates semantic LLM nodes from
deterministic tool, rule, and merge nodes, and uses a deterministic runtime to
resolve dependencies, parallel branches, FIFO resource waits, retries, and
merges. When a node or plan fails, an Engineer agent receives a root-to-branch
context and may patch only the failed branch, leaving final and merge contracts
and other branches immutable. For missing capabilities, the Engineer generates,
validates, and registers a new tool; a concrete trace shows a missing
\texttt{file\_checksum} tool being diagnosed as a capability gap, synthesized,
verified, hot-loaded, and reused to solve the task. For open-ended tasks,
\method{} instantiates the substrate as the automated-ReAct loop described
above.

Our contributions are:
\begin{itemize}
  \item A \textbf{planning-time determinism} formulation that explicitly
  separates deterministic tool/rule/merge nodes from semantic LLM nodes, so
  execution does not spend an LLM call on every deterministic step.
  \item A \textbf{two-level plan-graph runtime} for multi-agent tasks,
  including merge barriers, explicit LLM nodes, FIFO resource waiting, retries,
  and persistent node states.
  \item A \textbf{bounded repair and tool-growth protocol} in which the Engineer
  may patch only the editable branch scope and generated tools must pass a
  verification and registration path.
  \item An \textbf{automated-ReAct runtime} that fuses semantic reasoning and
  local chunk planning in one LLM call, with immutable task/hard constraints,
  history compression, no-progress detection, and a token budget.
  \item A controlled 336-run synthetic benchmark and a GAIA Level-1 evaluation
  with a paired React comparison. The ReAct baseline is partial (43/53) because
  an external search API quota was exhausted; we report both the paired subset
  and the full fused arm, including statistical and confounding caveats.
\end{itemize}

\section{Related Work}

\paragraph{LLM agents and ReAct.}
ReAct interleaves reasoning traces with tool calls~\cite{yao2023react}.
Subsequent work adds self-reflection~\cite{shinn2023reflexion}, iterative
refinement~\cite{madaan2023selfrefine}, and learned or designed agent
workflows. These systems demonstrate the value of tool use, but the basic loop
still asks an LLM to decide what to do after each observation. Our work
preserves LLM reasoning for semantic nodes while moving dependency, joining,
waiting, and retry decisions into a deterministic runtime, and fuses semantic
reasoning with local chunk planning.

\paragraph{Multi-agent systems and agent scaffolds.}
Voyager builds an embodied agent that grows a skill library in an open-ended
environment~\cite{wang2023voyager}. ADAS searches over agentic system designs
with an LLM~\cite{hu2024adas}, and AutoGen~\cite{wu2023autogen},
MetaGPT~\cite{hong2023metagpt}, and CAMEL~\cite{li2023camel} provide multi-agent
collaboration scaffolds. ExpeL extracts reusable experiences from
trajectories~\cite{zhao2024expel}. \method{} focuses on the execution substrate
needed before evolution can be bounded and audited: plan-level repairs are
branch-scoped, generated tools must pass a verification pipeline, and the
runtime keeps deterministic control over execution. Experience accumulation
and cross-task self-evolution are treated as future work on top of this
substrate.

\paragraph{Supervision, efficient agents, and runtime intervention.}
Recent systems show that runtime supervision and budget-aware intervention can
improve reliability and reduce token waste. AWorld uses an execution agent
supervised by an on-demand Guard agent that verifies and corrects reasoning,
with profile-aware interventions based on offline failure
fingerprints~\cite{xie2025aworld}. SupervisorAgent/SMAS uses an LLM-free
adaptive filter and memory-augmented correction, guidance, and purification to
reduce token consumption on GAIA~\cite{lin2025supervisor}. Our work is
complementary: rather than adding a separate supervisor to a per-step ReAct
loop, \method{} changes the execution substrate so deterministic chunks are
automated, failures are branch-scoped, and the model is invoked at semantic
boundaries. We also report a negative finding: an optional LLM Guard verifier
can falsely reject correct answers when evidence is truncated, so deterministic
constraints and explicit budget/progress checks are used as the primary
mechanisms in our GAIA configuration.

\paragraph{Tool use, memory, and benchmarks.}
Toolformer~\cite{schick2023toolformer} and ToolLLM~\cite{qin2023toolllm}
study tool learning and tool-oriented benchmarks. MemGPT~\cite{packer2023memgpt}
introduces hierarchical memory management for LLMs; GraphRAG~\cite{edge2024graphrag},
A-MEM~\cite{xu2025amem}, and Mem0~\cite{chhikara2025mem0} explore structured,
adaptive, and graph-based memory. LoCoMo~\cite{maharana2024locomo} and
LongMemEval~\cite{wu2025longmemeval} evaluate long-context conversational
memory. We use the GAIA benchmark~\cite{mialon2024gaia} for open-ended
multi-step tasks and SWE-bench/WebArena as broader agent benchmarks in related
work~\cite{jimenez2024swebench,zhou2024webarena}. In this paper, the
experience/memory layer is a supporting component; an isolated longitudinal
study of experience accumulation is left to future work.

\paragraph{Plan execution and failure recovery.}
Classical workflow and DAG engines separate task dependency resolution from
worker execution. We adapt this principle to LLM multi-agent systems: plans
are explicit graphs, node completion is a runtime event, and the LLM is
invoked only for semantic work. Bounded repair resembles transactional
recovery: a failure only allows changes within the failed node's editable
descendant scope, while final and merge contracts remain unchanged.

\section{Problem Setting and Design Goals}

We consider a task $x$ with workspace state and tools $\mathcal{T}$. An
episode produces a trajectory of observations, tool calls, and results, and
must end with a final answer satisfying the task's constraints (units,
rounding, format, ordering, and inclusion/exclusion conditions). We assume an
LLM $M$ is available through a tool-calling or chat interface, and that the
task may contain deterministic subtasks (file I/O, parsing, calculation,
merging) and semantic subtasks (interpretation, evidence selection, answer
formulation).

Our design goals are:
\begin{itemize}
  \item \textbf{D1: Semantic-boundary intervention.} The model is called when
  semantic reasoning is needed, not merely because a deterministic step has
  completed.
  \item \textbf{D2: Deterministic, bounded execution.} A chunk of ready
  deterministic nodes executes without LLM calls; dependencies, parallel
  branches, retries, and resource waits are runtime properties.
  \item \textbf{D3: Bounded repair and tool growth.} A local failure should be
  repairable without mutating unrelated branches or final/merge contracts;
  missing capabilities should be converted into verified, reusable tools.
  \item \textbf{D4: Hard constraints and bounded cost.} Original constraints
  and answer-format requirements must survive across rounds; no-progress loops
  and runaway context/token growth must be bounded.
  \item \textbf{D5: Safe fallback.} If planning or the automated loop fails
  structurally, the system should fall back to a conservative execution mode
  rather than silently fabricating a result.
\end{itemize}

\section{Method: \method}

\begin{figure}[t]
  \centering
  \includegraphics[width=\linewidth]{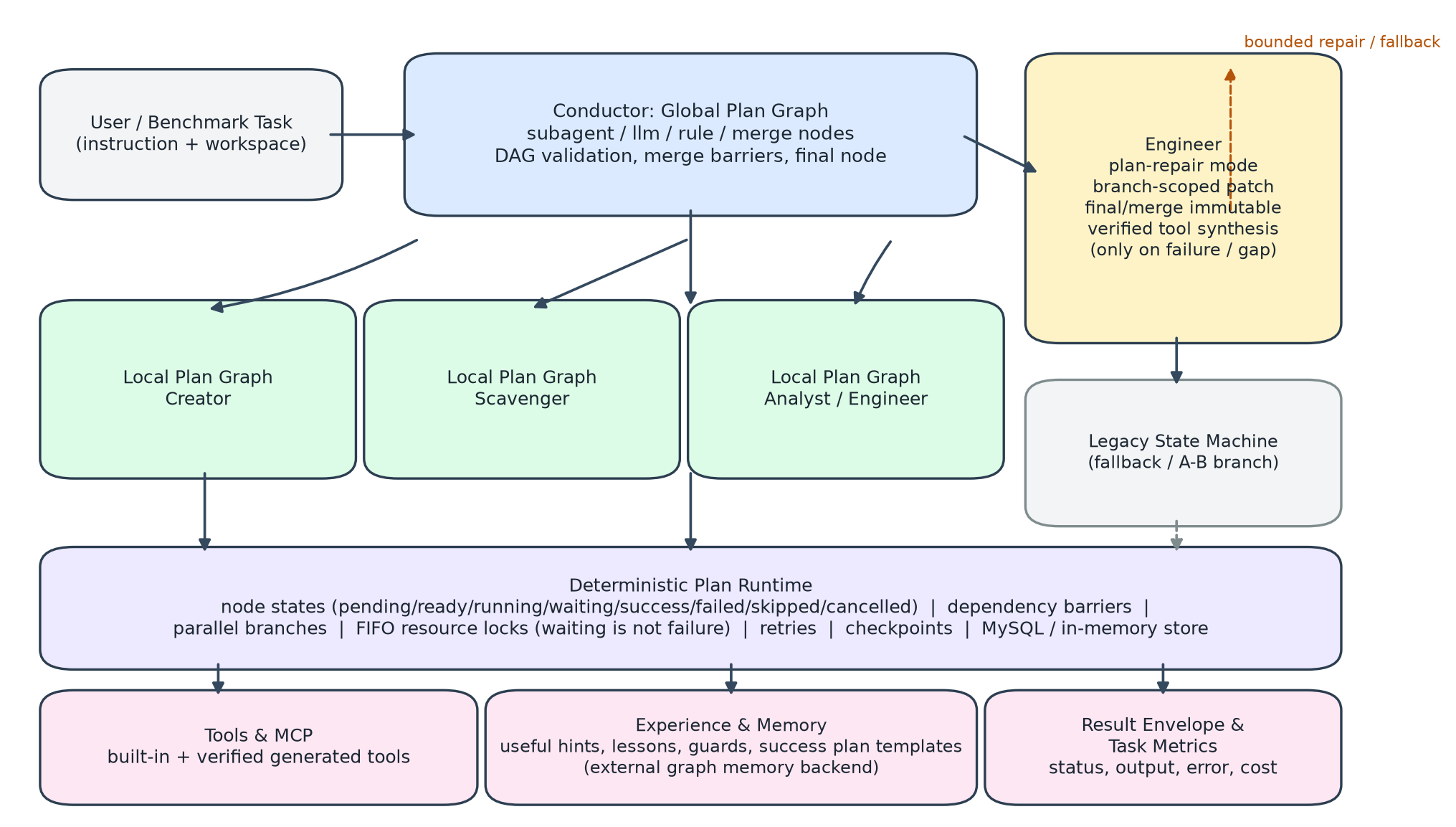}
  \caption{Overview of \method. A Conductor produces a global plan graph at
  sub-agent granularity; functional agents compile local tool-level graphs;
  the deterministic runtime executes dependencies, merges, retries, and FIFO
  resource waits. The Engineer performs branch-scoped repair and verified tool
  growth. The legacy state machine remains an explicit fallback/A-B branch.}
  \label{fig:architecture}
\end{figure}

\subsection{System Overview}

\method{} consists of a Conductor, functional agents (Creator, Scavenger, and
Analyst), an Engineer, a deterministic plan runtime, and a shared experience/
tool layer (Figure~\ref{fig:architecture}). A task has a recursive identifier:
the main task has an ID such as \texttt{abcd}, and sub-agent tasks use
\texttt{abcd-n1}, with deeper local branches such as \texttt{abcd-n1-n2}. The
store retains \texttt{root\_task\_id}, \texttt{parent\_task\_id}, and
\texttt{task\_id}, so final results are attributed to the main task while
branch results remain traceable.

\subsection{Hierarchical State Machine and Permission Levels}

Each agent executes an explicit state machine whose states and transition rules
are data rather than hard-coded branches. The system uses two permission levels:
Level~1 exposes \texttt{call\_tool}, \texttt{invoke\_child}, and
\texttt{reply}, while Level~2 unlocks additional states such as
\texttt{complete} when the agent is allowed to decide task completion.
State routing queries a shared registry and matches handlers dynamically.
Before a state transition, guard conditions check whether a tool exists, whether
arguments are structurally valid, and whether a wait/time threshold has been
exceeded. When a guard fails, the system routes to a typed fault path rather
than asking an LLM to improvise from an error string. The main recovery states
are:
\begin{itemize}
  \item \texttt{heal\_transient}: timeout, 429, or a temporary service error;
  \item \texttt{heal\_capability}: missing tool or missing capability;
  \item \texttt{heal\_usage}: malformed arguments or invalid tool usage;
  \item \texttt{heal\_config}: missing workspace/configuration;
  \item \texttt{heal\_code}: a framework defect, accepted only through a
  verification gate; live repository patching is disabled in reported runs.
\end{itemize}

\subsection{Two-Level Plan Graph}

A plan is a directed acyclic graph $\plan = (\nodes, \edges, n_{\mathrm{final}})$,
where each node $v \in \nodes$ has a unique ID, a type, dependencies, optional
resource declarations, and a failure policy. Conductor plans use node types
\texttt{subagent}, \texttt{llm}, \texttt{rule}, and \texttt{merge};
functional-agent plans use \texttt{tool}, \texttt{llm}, \texttt{rule}, and
\texttt{merge}. A Conductor plan may not contain tool nodes, and a local plan
may not call other sub-agents. This separation keeps sub-agents unaware of each
other's internal tools; cross-agent parallelism exists at the Conductor layer.

Tool nodes carry a tool name and arguments. Arguments may contain literal
values or references of the form
\verb|{"$ref": "n1", "path": "content"}|, allowing downstream nodes to consume
structured outputs without an intermediate LLM. Rule and merge nodes implement
deterministic operations including \texttt{collect}, \texttt{all\_success},
\texttt{any\_success}, \texttt{concat}, \texttt{compare},
\texttt{compare\_numbers}, \texttt{text}, and \texttt{final}. A merge node
with the default \texttt{run\_on\_failure} policy waits for all dependencies to
reach a terminal state so that a parent branch can inspect both successful and
failed child branches.

\subsection{Automated ReAct}

\begin{figure}[t]
  \centering
  \includegraphics[width=\linewidth]{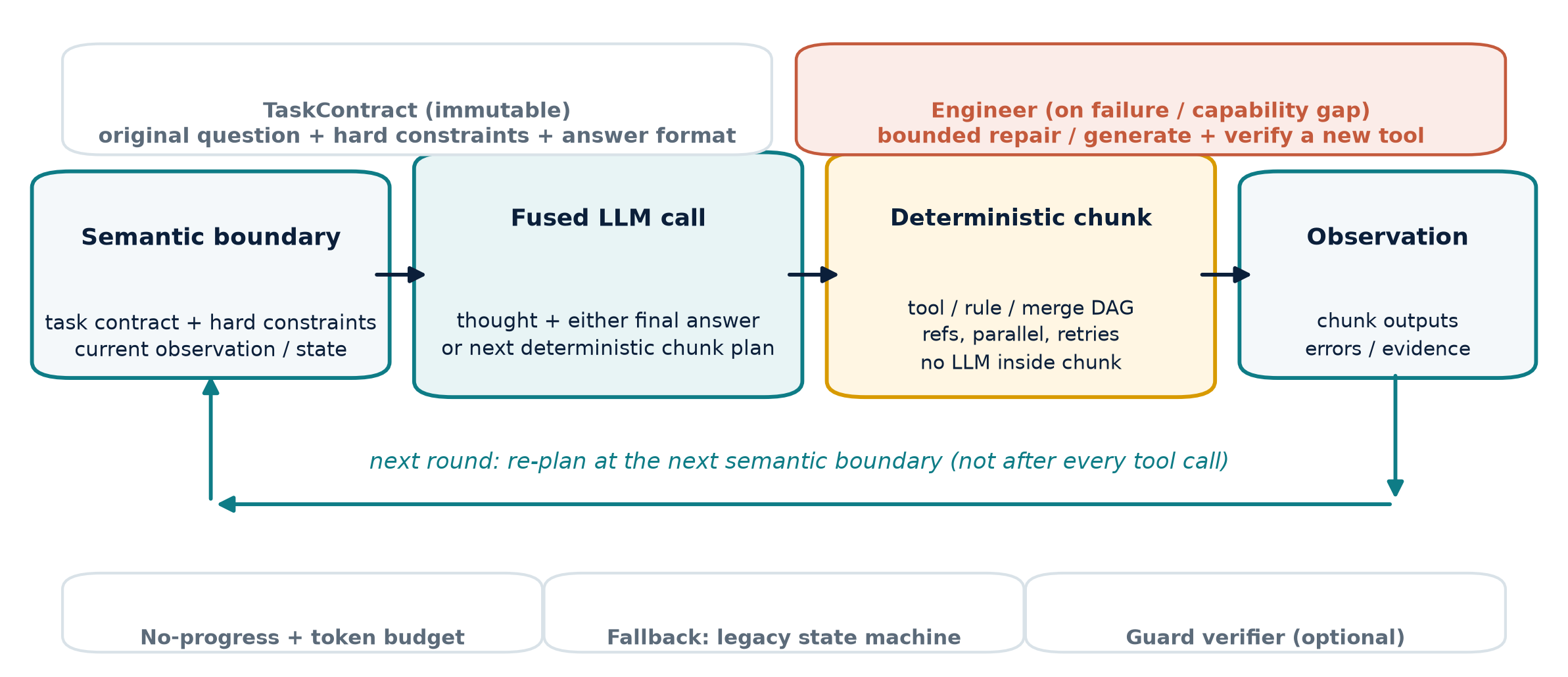}
  \caption{Automated ReAct loop. One fused LLM call receives the immutable
  task contract, constraints, and current observation; it either returns a
  final answer or emits a bounded deterministic chunk plan. The runtime
  executes the tool/rule/merge DAG without further LLM calls, and the chunk
  output becomes the next observation. The Engineer is invoked only on failure
  or capability gap; no-progress and token budgets bound long-tail loops.}
  \label{fig:automated-react}
\end{figure}

For open-ended tasks where a full static route is unlikely to survive, \method{}
uses an automated-ReAct loop (Figure~\ref{fig:automated-react}). Let $s_t$ be
the semantic state at round $t$: the original question, hard constraints, a
compressed summary of recent observations, and the last error (if any). The
loop executes:
\begin{enumerate}
  \item \textbf{Fused semantic step.} One LLM call receives $s_t$ and outputs
  a JSON object containing a short \texttt{thought}, a \texttt{done} flag,
  an optional \texttt{answer}, and (if not done) a bounded
  \texttt{plan} of deterministic nodes and a \texttt{final\_node}.
  \item \textbf{Chunk validation.} The runtime filters the plan to allowed
  deterministic types (\texttt{tool}, \texttt{rule}, \texttt{merge}),
  validates the DAG, and rejects empty or malformed plans.
  \item \textbf{Deterministic execution.} The chunk executes without LLM nodes,
  including references, parallel branches, retries, and merges. Tool errors
  and runtime failure envelopes are recorded.
  \item \textbf{Observation update.} The chunk output becomes the next
  observation. Only the last few rounds and clipped outputs are injected into
  the next prompt to keep context bounded; the original question and hard
  constraints are injected verbatim every round.
\end{enumerate}
The LLM is thus invoked at semantic boundaries, not after every tool call.
Unlike a separate planner-only call, planning is fused into the same semantic
step; unlike standard ReAct, the action is a small deterministic DAG rather
than a single tool call.

\subsection{Hard Constraints, Validation, and Bounded Histories}

We store an immutable task contract containing the original question verbatim,
a compact hard-constraint list, and an explicit answer-format requirement.
Constraints are extracted conservatively (e.g., unit in the question,
thousand-hour conversion, rounding, no comma separators, scene-heading
setting only, first/earliest ordering), while the original question always
remains the source of truth. Every fused prompt includes:
\begin{itemize}
  \item the original question verbatim;
  \item the hard-constraint list;
  \item a final-answer format requirement (e.g., numeric-only when the
  question supplies the unit; no extra modifiers; no Markdown/JSON wrappers).
  \end{itemize}
Final answers are normalized/validated before being accepted: empty answers,
tracebacks, \texttt{exit\_code}/\texttt{STDOUT} wrappers, and tool-error strings
are rejected; format-specific normalizations are applied where the question
explicitly defines the format. The runtime also keeps the last few rounds with
limited output length; this prevents the accumulation of tens of thousands of
round tokens during failed attempts.

\subsection{Bounded Repair and Tool Growth}

When a node fails with a structurally repairable error, the Engineer receives
only the context from the root task to the failed branch. For a failed node
$f$, the editable scope is computed from $f$ and its single-parent descendant
branch, excluding the final node, merge nodes, and nodes reachable from other
parallel branches. A patch is accepted only if it keeps node IDs unique,
preserves the final node and all immutable nodes, avoids cycles and dangling
dependencies, and stays within the editable scope. Accepted patches increment
the plan version and reschedule only the affected branch; unaffected nodes keep
their recorded results. Repair attempts are capped, and rejected/exhausted
repairs produce a structured terminal failure.

Capability gaps follow a separate path. When a tool is missing, the error is
classified as \texttt{capability\_gap} (for example, \texttt{heal\_capability}),
and the Engineer may generate, validate, test, and register a new local tool.
In a real trajectory from our benchmark, the task asked to read
\texttt{checksum\_data\_0.txt}, compute its SHA-256 with a tool named
\texttt{file\_checksum}, write the digest to \texttt{checksum\_out\_0.txt},
and reply \texttt{DONE}. The initial tool set contained seven tools and no
\texttt{file\_checksum}. The first call returned ``tool does not exist''; the
state machine entered the fault path, diagnosed a capability gap, and the
Engineer generated and verified \texttt{file\_checksum}. The tool registry
changed from 7 to 8 tools, the task was retried, and the tool, file write, and
final answer succeeded (39.01\,s, 12,114 tokens, one repair). This path is a
bounded form of capability evolution, not unbounded code modification; live
code patching was disabled in all reported runs.

\subsection{No-Progress, Budgets, and Optional Verification}

Automated ReAct can still loop if each round produces a slightly different
query or output without solving the task. We therefore add:
\begin{itemize}
  \item \textbf{Action/error repetition detection}: repeated identical
  plan/tool arguments or identical error signatures count as stalled rounds.
  \item \textbf{Query/URL novelty}: normalized query-token Jaccard similarity
  above a threshold (0.90 in our GAIA configuration) flags low-novelty
  searches; repeated URL-only reads are not penalized by themselves because a
  larger character budget or a different section can be legitimate.
  \item \textbf{Cost bounds}: a hard token budget (120k in GAIA runs), a tool
  call budget, and a maximum number of rounds. The runtime stops and reports
  \texttt{no\_progress\_stall}, \texttt{token\_budget\_exceeded}, or
  \texttt{max\_rounds\_exceeded} rather than silently burning budget.
  \item \textbf{Optional Guard verifier}: an independent LLM verifier can check
  final answers against evidence. In our Level-1 GAIA experiments, Guard was
  disabled after observing false rejects when evidence was truncated; it is
  kept as an ablation/optional component rather than a primary mechanism.
\end{itemize}

\subsection{Legacy Fallback and Persistence}

If planning fails or a structural error cannot be repaired, \method{} falls
back to a conservative legacy state machine. Node states, transitions, plan
versions, and events are recorded in a store (MySQL-backed or in-memory fallback
when unavailable), so runs remain auditable. This fallback preserves
reliability without forcing an LLM decision at every execution step.

\section{Experimental Setup}

\subsection{Controlled 336-Run Synthetic Benchmark}

We construct a deterministic benchmark with two categories and seven templates:
four composite-error templates and three parallel-task templates
(Table~\ref{tab:synthetic-tasks}). Each template is instantiated with four
variants across three rounds, producing $7 \times 4 \times 3 = 84$ tasks per
arm. The four arms are:
\begin{itemize}
  \item \textbf{SOLAR-MA (Plan Graph)}: plan graph mainline with deterministic
  runtime, Engineer repair, and tool growth;
  \item \textbf{SOLAR-MA (Legacy SM)}: same system with the plan graph disabled
  and the legacy state machine enabled;
  \item \textbf{ReAct}: single-agent ReAct with the same initial tools and no
  self-repair/experience;
  \item \textbf{Vanilla LLM}: no tools and no agent loop.
\end{itemize}
Both SOLAR arms use the same initial tools, database/workspace isolation,
deterministic judging, and fault-injection plan; the only intended difference
is the execution substrate. The model is DeepSeek-chat at temperature zero.
The fault plan supports \texttt{fail\_once} (first $n$ calls return a
503-style error) and \texttt{fail\_always}. The judge checks exact output
files, unchanged input files, and required response tokens. We use Wilson 95\%
confidence intervals and pair runs by the same \texttt{(round, template,
variant)} instance.

\begin{table}[t]
\small
\centering
\caption{Synthetic benchmark task families.}
\label{tab:synthetic-tasks}
\begin{tabular}{lll}
\toprule
Family & Template & Required behavior \\
\midrule
Composite error & double transient & read fail-once + write fail-once; transform and write \\
Composite error & transient + conflict & read fail-once; detect conflict; write CONFLICT \\
Composite error & transient + bad JSON & read fail-once; detect invalid JSON; write status \\
Composite error & transient + missing checksum & read fail-once; generate/verify \texttt{file\_checksum} \\
Parallel task & echo3 / echo4 & independent \texttt{slow\_echo} calls + ordered concat/write \\
Parallel task & mixed & slow echoes + calculator + ordered concat/write \\
\bottomrule
\end{tabular}
\end{table}

\subsection{GAIA Level-1}

We evaluate on the GAIA validation Level-1 split~\cite{mialon2024gaia} (53
tasks) with \texttt{deepseek-flash} at temperature zero and thinking disabled,
using the same tool set and multimodal image tool for both arms. Both arms have
a 60-LLM-call cap and share the same answer normalization. The fused arm uses
automated ReAct with deterministic tool/rule/merge chunks, Engineer bounded
repair/tool growth, immutable task/hard constraints, no-progress detection
(limit 3), token budget 120k, max 18 rounds, and compressed histories. Guard is
disabled for these L1 runs after the false-reject finding described earlier.
The ReAct baseline uses standard native tool-calling ReAct with the same model,
tools, multimodal access, answer normalization, and 60-call cap, but without
the fused planner/runtime, Engineer, contract, or budget guards.

The ReAct baseline was stopped after 43/53 tasks because the external search
API quota (Tavily) was exhausted. We therefore report (a) the full fused 53-task
arm and (b) the paired 43-task subset completed by both arms. We do not compare
36/53 against 24/43 as if they shared a denominator. On the 10 unrun ReAct
tasks, fused passed 7/10; even if ReAct passed all remaining tasks, its
full-53 total would be 34/53, below the fused 36/53. This bound is only a sanity
check, not a substitute for the paired evaluation. We also report an additional
paired analysis excluding the nine ReAct runs that hit the 60-call cap. We will
update this preprint with the complete 53-task ReAct baseline and component
ablations when external search quota is restored.

\subsection{Metrics}

We report task success, wall-clock latency, total tokens (prompt and completion
usage), LLM calls, tool calls, cap-hit rate, and token-budget hits. We use
Wilson 95\% confidence intervals for success rates, paired discordance counts,
and exact McNemar tests. Token distributions are skewed by cap-hit runs, so we
report both mean and median tokens. We also report total tokens and a non-cap
subset analysis to separate sustained cost from pathological cap failures.

\section{Results}

\subsection{Controlled Synthetic Benchmark}

\begin{figure}[t]
  \centering
  \includegraphics[width=\linewidth]{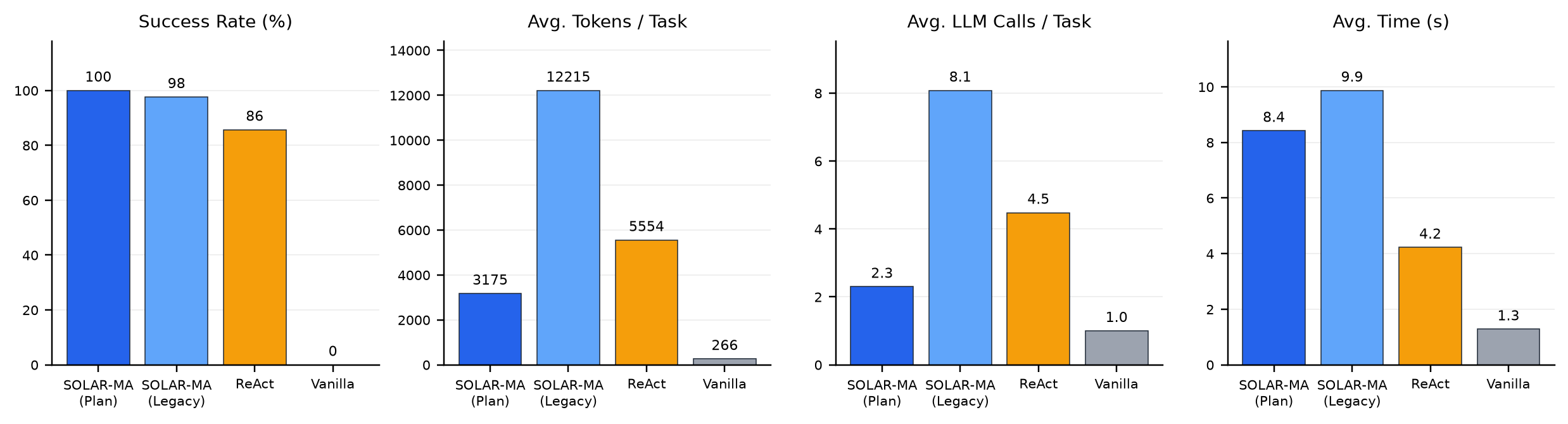}
  \caption{Controlled 336-run benchmark overview: success rate, average tokens
  per task, average LLM calls per task, and average time per task.}
  \label{fig:synthetic-results}
\end{figure}

Table~\ref{tab:synthetic-overall} and Figure~\ref{fig:synthetic-results}
summarize the 336 runs. SOLAR-MA with the plan graph solves all 84 tasks
(100.0\%, Wilson 95\% CI $[95.6, 100.0]$), compared with 82/84 (97.6\%,
$[91.7, 99.3]$) for the legacy state machine, 72/84 (85.7\%) for ReAct, and
0/84 for the vanilla LLM. The plan-graph arm reduces average tokens by 74.0\%
and LLM calls by 71.5\% relative to the legacy state machine, and reduces tool
calls by 41.8\% (Table~\ref{tab:synthetic-overall}). Its average latency is
8.42\,s versus 9.87\,s for legacy (14.7\% lower), while lightweight ReAct is
faster on this synthetic setup (4.22\,s); this negative latency result is
consistent with the planning overhead in the synthetic harness and motivates
the fused loop, which avoids a separate planner pass.

\begin{table}[t]
\small
\centering
\caption{Synthetic 336-run benchmark: 84 tasks per arm (7 templates $\times$
4 variants $\times$ 3 rounds). `Tokens / success' is average tokens divided by
success rate; a dash denotes zero successes.}
\label{tab:synthetic-overall}
\begin{tabular}{lrrrrrrr}
\toprule
Arm & Pass & Success & Avg.\ Time (s) & Avg.\ Tokens & Avg.\ LLM & Avg.\ Tools & Tokens / success \\
\midrule
SOLAR-MA (Plan Graph) & 84/84 & 100.0\% & 8.42 & 3,175.4 & 2.30 & 4.13 & 3,175.4 \\
SOLAR-MA (Legacy SM) & 82/84 & 97.6\% & 9.87 & 12,215.2 & 8.08 & 7.10 & 12,513.2 \\
ReAct & 72/84 & 85.7\% & 4.22 & 5,554.5 & 4.48 & 4.87 & 6,480.3 \\
Vanilla LLM & 0/84 & 0.0\% & 1.28 & 265.5 & 1.00 & 0.00 & -- \\
\bottomrule
\end{tabular}
\end{table}

The paired comparison shows two tasks solved only by the plan graph and none
solved only by the legacy state machine. The success difference of $+2.4$
percentage points is small and not statistically decisive with 84 paired
samples; the clearer result is a consistent cost reduction without observed
regression. Composite-error tasks account for most of the benefit: on the 48
composite-error tasks, the plan graph solves 48/48 versus 46/48 for legacy,
with 80.3\% fewer tokens and 75.2\% fewer LLM calls. All 12 ReAct failures are
on the missing-checksum template: ReAct honestly reports the missing tool but
cannot generate or register it. The plan graph includes a capability-generation
path; the missing-checksum task first incurs capability setup, while later
variants and rounds reuse the verified tool. In round~1, the first variant takes
23.74\,s, whereas later variants and rounds reuse the tool in roughly 5--6\,s.
We do not interpret this as general self-improvement; it combines tool reuse,
template retrieval, and run-to-run variance, and a controlled longitudinal
study is future work.

\subsection{GAIA Level-1: Full Fused Arm}

The fused automated-ReAct arm completes all 53 Level-1 tasks and solves
36/53 (67.9\%, Wilson 95\% CI $[54.5, 78.9]$). Average tokens are 24,080
(median 11,519), average LLM calls are 6.89 (median 4), average tool calls are
8.55, and average wall-clock time is 59.89\,s (median 14.81\,s). No fused run
hits the 60-LLM-call cap; one run hits the 120k token budget
(\texttt{cca530fc}, an image/chess task). Of the 17 fused failures, 10 are
semantic or answer-format errors and 7 are bounded long-tail stops
(\texttt{max\_rounds\_exceeded}, \texttt{no\_progress\_stall}, or token
budget). Table~\ref{tab:gaia-main} reports the main GAIA summary.

\begin{table}[t]
\small
\centering
\caption{GAIA Level-1 results. The ReAct baseline is partial because an
external search-API quota was exhausted at 43/53. The paired subset is the
main comparison; full-53 fused is shown separately for completeness.}
\label{tab:gaia-main}
\begin{tabular}{lrrrrrrrr}
\toprule
Arm & $n$ & Pass & Acc.\ (95\% CI) & Avg.\ Tokens & Median Tokens & Avg.\ LLM & Avg.\ Tools & Avg.\ Time (s) \\
\midrule
Automated ReAct (full L1) & 53 & 36 & 67.9\% [54.5, 78.9] & 24,080 & 11,519 & 6.89 & 8.55 & 59.89 \\
Automated ReAct (paired) & 43 & 29 & 67.4\% [52.5, 79.5] & 24,621 & 12,119 & 7.16 & 8.84 & 63.55 \\
ReAct baseline (partial) & 43 & 24 & 55.8\% [41.1, 69.6] & 682,053 & 21,673 & 17.98 & 22.42 & 76.15 \\
\bottomrule
\end{tabular}
\end{table}

\subsection{GAIA Level-1: Paired Comparison}

On the 43 paired tasks, automated ReAct solves 29/43 (67.4\%) and ReAct solves
24/43 (55.8\%), a difference of $+5$ tasks ($+11.6$ percentage points).
Table~\ref{tab:gaia-paired} shows the discordance matrix: 24 tasks are solved
by both arms, five only by automated ReAct, none only by ReAct, and 14 by
neither. The exact paired McNemar test gives one-sided $p=0.03125$ and
two-sided $p=0.0625$. We treat the accuracy difference as directional rather
than statistically decisive at the two-sided 0.05 level; the confidence
intervals overlap. The five fused-only tasks are:
\begin{itemize}
  \item \texttt{e1fc63a2}: ReAct answered 17000; gold 17 (unit conversion);
  \item \texttt{4b6bb5f7}: ReAct copied \texttt{INT. THE CASTLE - DAY}; gold
  \texttt{THE CASTLE} (answer format/scope);
  \item \texttt{935e2cff}: ReAct hit the 60-call cap; automated ReAct passed;
  \item \texttt{50ad0280}: ReAct paraphrased the sentence; gold required the
  exact target sentence;
  \item \texttt{7d4a7d1d}: ReAct answered \texttt{22 years}; gold \texttt{22}.
\end{itemize}
Four of the five fused-only tasks are answer-constraint/format cases; one is a
cap-failure recovery. This is consistent with the contract and bounded-runtime
design, but we do not claim that every difference is caused by one component
(see Limitations).

\begin{table}[t]
\small
\centering
\caption{Paired outcome matrix on the 43 tasks completed by both arms.}
\label{tab:gaia-paired}
\begin{tabular}{lrrrr}
\toprule
Pair outcome & Both pass & Fused only & ReAct only & Both fail \\
\midrule
Tasks ($n=43$) & 24 & 5 & 0 & 14 \\
\bottomrule
\end{tabular}
\end{table}

\begin{figure}[t]
  \centering
  \includegraphics[width=\linewidth]{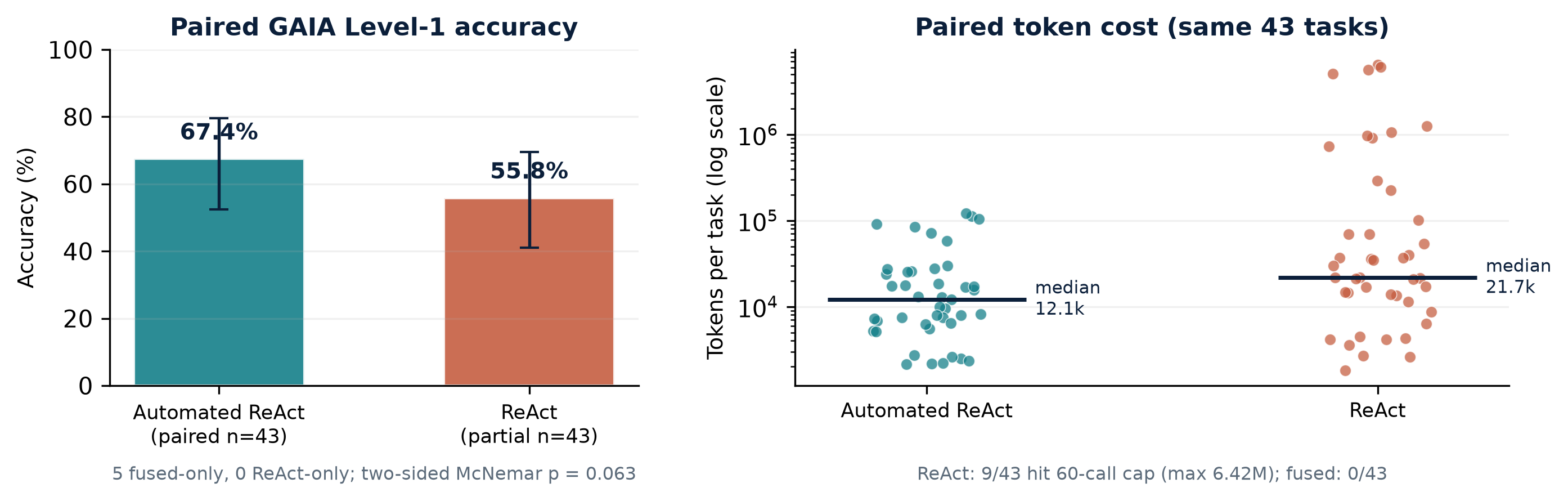}
  \caption{Left: paired GAIA Level-1 accuracy on the 43 tasks completed by
  both arms. Right: token cost per task on the same paired tasks (log scale);
  the black bars mark medians. ReAct has a heavy cap-hit tail (9/43 at the
  60-LLM-call cap, max 6.42M tokens); automated ReAct has no 60-call cap hits.}
  \label{fig:gaia-paired}
\end{figure}

Figure~\ref{fig:gaia-paired} visualizes the paired accuracy and token cost.
The token distribution is highly skewed by ReAct's long-tail runs: nine of
43 ReAct runs (20.9\%) hit the 60-call cap, with a maximum of 6,416,221 tokens.
Automated ReAct has zero 60-call cap hits on the paired subset; one run hits
the 120k token budget. On the paired set, mean tokens drop from 682,053 to
24,621 ($-96.4\%$), median tokens from 21,673 to 12,119, mean LLM calls from
17.98 to 7.16 ($-60.2\%$), and mean tool calls from 22.42 to 8.84 ($-60.6\%$).
Total tokens are 1,058,706 versus 29,328,289 on the same 43 tasks. Excluding
the nine cap-hit ReAct tasks ($n=34$), automated ReAct solves 28/34 versus
24/34 for ReAct, with mean tokens 11,602 versus 37,403 and mean LLM calls
4.21 versus 6.85.

\subsection{Repair and Tool-Growth Evidence}

The synthetic benchmark's missing-checksum template isolates the tool-growth
path: ReAct cannot synthesize or register a missing tool and fails all 12
instances, whereas the plan-graph/Engineer path generates and verifies the tool
and reuses it. The GAIA paired results expose a complementary reliability
effect: ReAct's per-step loop frequently exceeds the shared 60-call cap and
consumes millions of tokens, whereas the automated loop's progress and token
guards bound the cost and fail explicitly when stuck. The implementation
records tool-generation and repair events, enabling the complete replay of a
recovery trace (capability gap $\rightarrow$ tool synthesis/validation
$\rightarrow$ registry reload $\rightarrow$ retry success).

\section{Discussion, Limitations, and Threats to Validity}

\paragraph{Accuracy and statistical strength.}
On the paired 43 GAIA tasks, the accuracy advantage is +5 tasks (+11.6
percentage points), with all five discordant tasks favoring automated ReAct.
The two-sided exact McNemar test is $p=0.0625$, so we do not claim statistical
significance at the conventional 0.05 level; the Wilson intervals overlap. The
result is best described as a consistent directional signal accompanied by a
large, robust cost reduction and elimination of cap failures. A full 53-task
ReAct rerun after restoring search quota is needed to strengthen the accuracy
comparison; we will update this preprint with the complete run and component
ablations.

\paragraph{Partial baseline and ordering.}
The ReAct baseline was stopped at 43/53 because the external search provider's
quota was exhausted. These 43 tasks are the first 43 in evaluation order, not a
random subset; external conditions may change over time. We report the paired
43 subset and avoid comparing 36/53 with 24/43. Even under the optimistic
assumption that ReAct solves all 10 remaining tasks, its full-53 score would be
34/53 (below fused 36/53), but we treat this only as a sanity bound.

\paragraph{System-level comparison and confounds.}
The GAIA comparison is between the full automated-ReAct system and standard
ReAct. The fused arm includes deterministic chunking, Engineer repair/tool
growth, task/hard-constraint contracts, answer normalization, history
compression, no-progress detection, and a token budget. It therefore measures
a system-level advantage, not the isolated effect of chunking alone. The
controlled 336-run synthetic benchmark provides mechanism evidence for the
plan-graph runtime and repair/tool-growth path, but it is not a GAIA chunking
ablation. An isolated GAIA chunk-only ablation and an ablation of Guard,
Engineer, and budgets are left for follow-up.

\paragraph{External API and benchmark leakage.}
Web search, page extraction, and multimodal tools make GAIA runs
non-deterministic. A search result may hit benchmark datasets or answer traces;
we observed such a hit during analysis and treat web-leakage auditing as
required future work. The fused arm also has known failures: long-tail tasks
where pages are blocked or APIs time out, one image/chess task that hits the
token budget, and semantic/format errors (e.g., over-specified answers). We do
not claim that automated ReAct solves GAIA.

\paragraph{Guard verifier.}
An optional independent LLM Guard was tested during development. On Level-1
tasks it rejected correct answers when its prompt received truncated evidence
(the answer and the supporting text were split across chunks). We therefore
disabled Guard for the reported GAIA runs and rely on deterministic validation,
constraint contracts, and budgets. This is a negative result about naive
LLM-on-LLM verification and motivates deterministic-first verification in
safety-critical settings.

\paragraph{Model, scale, and reproducibility.}
Our GAIA experiments use one model (\texttt{deepseek-flash}, temperature zero,
thinking disabled) and a single run per task; the synthetic benchmark uses
\texttt{deepseek-chat}. Cross-model robustness, repeated seeds, and provider
version drift are not fully measured. The exact configurations and run IDs are
reported in Appendix~\ref{app:repro} to support reproducibility. Live code
patching and unbounded self-modification are disabled by design.

\section{Conclusion}

We presented \method, a plan-centric multi-agent framework that treats the LLM
as a necessary intervention in a controlled execution system rather than the
sole general solver. \method{} combines a deterministic plan runtime,
branch-scoped bounded repair and verified tool growth, immutable task/hard
constraints, and an automated-ReAct loop that fuses semantic reasoning with
bounded deterministic chunks. On a 336-run controlled benchmark, the plan-graph
mainline matched or exceeded the legacy state machine and ReAct in success
while sharply reducing tokens and LLM calls. On GAIA Level-1, automated ReAct
completed all 53 tasks (36/53) and, on a 43-task paired subset against a
partially completed ReAct baseline, solved 29/43 versus 24/43 with
substantially lower mean/median tokens and zero 60-call cap failures. The
remaining work is clear: a full 53-task ReAct rerun when search quota is
available, isolated component ablations on GAIA, broader models/seeds, and
experience accumulation on top of the bounded execution substrate.

\section*{Reproducibility and Code Availability}

The synthetic benchmark runner, task generator, deterministic judge, and
aggregation scripts are in \texttt{benchmarks/plan\_graph\_eval/}; the plan
runtime is in \texttt{shared/plan\_graph/}. The GAIA evaluation harness is in
\texttt{eval/gaia/}, with fused-agent and React-baseline implementations in
\texttt{domain/gaia/agents/}. Raw synthetic results are in
\texttt{evolution\_runs/pg\_full\_r3v4\_final/}. GAIA fused results are in
\texttt{runs/paperA\_fused\_noguard\_l1\_53\_full/results.json}, the partial
React baseline is in \texttt{runs/paperA\_react\_flash\_l1\_53\_v3/results.jsonl},
and paired statistics are in \texttt{runs/paperA\_partial\_react\_stats.json}.
A replay page and trace artifacts for the tool-growth demonstration are
included in the project repository. Code, benchmark harness, and released
artifacts are available at
\url{https://github.com/fishysalt/solar-ma-automated-react}.

\appendix
\section{Synthetic Benchmark Details}
\label{app:benchmark}

Each SOLAR arm uses its own isolated MySQL database and workspace. The initial
tool set is \texttt{calculator}, \texttt{text\_stats}, \texttt{sorted\_words},
\texttt{text\_transform}, \texttt{read\_file}, \texttt{write\_file},
\texttt{list\_files}, and \texttt{slow\_echo}. The fault plan is supplied
through a JSON file read by the tools; \texttt{fail\_once} injects a transient
503-style error for the first $n$ calls and \texttt{fail\_always} keeps the tool
unavailable. The judge verifies exact output files, unchanged input files, and
required response tokens. Wilson intervals use $z=1.96$; paired comparisons use
identical \texttt{(round, template, variant)} instances. Both SOLAR arms use
the same initial tools and fault semantics; the plan-graph arm differs in its
execution substrate. Live repository code patching is disabled.

\section{Plan Runtime and Repair Scope}
\label{app:repair}

Let $D(v)$ be the dependency set of node $v$. A node is ready when all required
dependencies are terminal (success by default, or any terminal state when the
node is marked \texttt{run\_on\_failure}). For a failed node $f$, the editable
scope is computed from $f$ and its single-parent descendant branch, excluding
$n_{\mathrm{final}}$, merge nodes, and nodes reachable from other parallel
branches. A repair patch must preserve all nodes outside this scope and
preserve $n_{\mathrm{final}}$; otherwise it is rejected. Accepted patches
increase the plan version and reschedule only the editable scope, while
unaffected nodes keep their recorded results.

\section{GAIA Configuration and Partial-Baseline Details}
\label{app:repro}

\paragraph{Fused automated-ReAct configuration.}
Model: \texttt{deepseek-flash}, temperature $0$, thinking disabled; Qwen
multimodal tool enabled; maximum 60 LLM calls; fused planner/boundary LLM;
deterministic tool/rule/merge chunks; Engineer enabled; Guard disabled for L1;
no-progress limit 3; query-similarity threshold 0.90; maximum 18 fused rounds;
token budget 120,000; history window 4 rounds with latest output 8,000
characters and older outputs 2,000 characters; answer normalization shared
with React. Fused run IDs: \texttt{paperA\_fused\_noguard\_l1\_20\_v1} (first
20 tasks), \texttt{paperA\_fused\_noguard\_l1\_rest33\_v1} (remaining 33 tasks),
merged into \texttt{runs/paperA\_fused\_noguard\_l1\_53\_full/results.json}.

\paragraph{ReAct baseline configuration.}
Same model, tools, multimodal access, temperature, and answer normalization;
standard native tool-calling ReAct; maximum 60 LLM calls; no Engineer, contract,
no-progress, or token budget; run ID
\texttt{paperA\_react\_flash\_l1\_53\_v3}. It completed 43 tasks before the
external Tavily quota was exhausted. The missing 10 tasks are listed in the
statistics artifact; on those tasks fused passed 7/10 and failed 3/10. The
paired 43 tasks are the first 43 tasks in evaluation order; the paired
discordance, exact McNemar test, Wilson intervals, and cap statistics are
computed from the saved result files.

\bibliographystyle{plain}
\bibliography{references}

\end{document}